\documentclass[sigconf, nonacm]{acmart}

\usepackage[utf8]{inputenc} 
\usepackage[T1]{fontenc}    
\usepackage{hyperref}       
\usepackage{url}            
\usepackage{booktabs}       
\usepackage{amsfonts}       
\usepackage{nicefrac}       
\usepackage{microtype}      
\usepackage{xcolor}         
\usepackage{graphicx}      
\usepackage{multirow}      
\usepackage{algpseudocode}
\usepackage{algorithm}

\AtBeginDocument{%
  }

\title{Scalable Tokenization of Transactional Payment Data for Generative AI Modeling}

 \author{%
   Ngoc Minh Tran \qquad Arjun Dussa \qquad Stephen P.~Flinter \qquad James Conway \\[0.5em]
   Mastercard Ireland \\
   \texttt{\{ngocminh.tran, arjun.dussa, steve.flinter, james.conway\}@mastercard.com}
 }

\begin{document}

\begin{abstract}
The growing interest in Large Tabular Models (LTMs) \citep{borisov2022deep, somvanshi2024survey, jiang2025representation} has driven the adoption of Transformer architectures \citep{vaswani2017attention} for tabular data. A key challenge in scaling these models to massive datasets of hundreds billions of rows is tokenization. Traditional approaches that assign one token per unique categorical value fail when high-cardinality features, such as merchant identifiers, exceed millions of distinct values. This in turn leads to vocabulary sizes that are infeasible to train under realistic memory and compute budgets. In this paper, we present a scalable tokenization framework for transformer-based modeling of payment transaction data. The framework decomposes high-cardinality categorical features into fixed-length sub-token sequences drawn from a compact sub-vocabulary, reducing vocabulary size by 40-99\% while guaranteeing valid transaction reconstruction during decoding.
\end{abstract}

\maketitle

\section{Introduction}
\label{Introduction}
Payment transaction data is a particularly demanding application of this paradigm: each transaction is a multi-field record of categorical and numerical features, ordered chronologically per cardholder, and real-world datasets routinely contain hundreds of billions of rows across millions of unique entities. A central challenge in developing LTMs on this scale is tokenization. When high-cardinality features, such as merchant identifiers, exceed millions of unique values, the standard one-token-per-value approach produces embedding tables that dominate model parameters, causing out-of-memory failures that prevent training entirely.

We present a scalable tokenization framework that decomposes high-cardinality categorical features into fixed-length sub-token sequences drawn from a compact sub-vocabulary. The decomposition is invertible, i.e. the original identifier can be reconstructed exactly from its sub-tokens, which guarantees that every decoded transaction maps to a valid entity. This distinguishes our approach from hash-based embedding compression, which is lossy, and from text-based subword tokenization, which targets open-vocabulary generation rather than closed-vocabulary entity references. The scaled tokenizer reduces vocabulary size by 40--99\%, delivers upto 21$\times$ training speedups on the encoder,  improves decoder prediction accuracy, and produces higher-quality contextual embeddings.

\section{Related Work}
\label{Related-Work}
Tokenizing heterogeneous payment data requires encoding categorical fields of
vastly different cardinalities, discretizing skewed numerical attributes, and
composing multi-field records into temporal sequences. We organized prior work
along these axes.

\subsection{Feature Tokenization and Encoding}
Early tabular transformers established how columns enter attention. TabTransformer
\citep{huang2020tabtransformer} contextualized categorical embeddings but left
numerical features as raw scalars, while FT-Transformer \citep{gorishniy2021revisiting}
projected every column into a shared embedding space, showing that the participation of uniform features
matters more than architectural novelty. Subsequent works explored
inter-sample attention \citep{somepalli2021saint} and schema-transferable column
tokenization \citep{wang2022transtab, zhu2023xtab}, while text-serialization
approaches tokenize each cell as sub-words for generative modeling
\citep{borisov2023great}.

For high-cardinality categoricals, standard embedding tables scale as
$O(n \times d)$ and become prohibitive beyond millions of values. Compositional
embeddings \citep{shi2020compositional} and Deep Hash embeddings \citep{kang2021deep} reduce this cost through hash partitions or on-the-fly generation, at the price of collisions and distributional bias. In the transaction domain, TransactionGPT \citep{dou2025transactiongpt} applies compositional embeddings to millions of merchants, and TREASURE \citep{yeh2025treasure} targets the output prediction head at a similar scale. Crucially, these techniques operate at the embedding or loss layer:
they change how tokens are \emph{represented}, not how many distinct tokens the
vocabulary must enumerate. For numerical features, quantization is standard, from
equal-width \citep{padhi2021tabformer} and quantile bins \citep{stein2024step} to
log transforms \citep{dou2025transactiongpt} and piecewise-linear encodings
\citep{gorishniy2022embeddings}; recent industrial models also adopt learned
percentile buckets \citep{ostroukhov2026pragma}.

\begin{figure}
    \centering
    \includegraphics[width=0.92\linewidth]{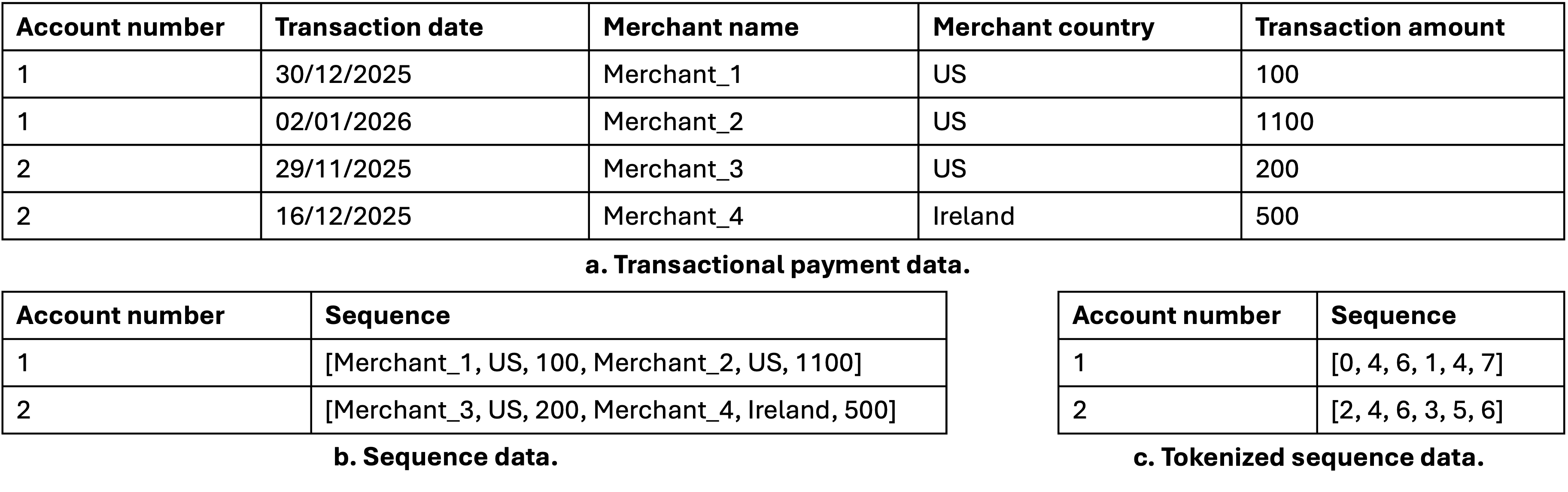}
    \caption{Transaction payment data representation.}
    \label{Fig-Txn-Data-Rep}
\end{figure}

\subsection{Foundation Models for Transactions}
TabFormer \citep{padhi2021tabformer} introduced the hierarchical field/sequence
paradigm, later refined with time-aware encodings \citep{zhang2023fatatrans} and
unified numerical representations \citep{luetto2025unittab}; STEP
\citep{stein2024step} instead flattens all fields into a single autoregressive
stream. At scale, autoregressive pre-training yields transferable representations
\citep{skalski2023foundation, dou2025transactiongpt}, and industrial foundation
models increasingly separate static and dynamic attributes for high-volume data
\citep{yeh2025treasure, ostroukhov2026pragma}. Complementary
directions include contrastive self-supervision \citep{babaev2022coles,
bazarova2024universal}, earlier recurrent and graph encoders
\citep{babaev2019etrnn, khazane2019deeptrax}, and recent behavioral autoregressive models \citep{bruelgabrielsson2025behaviorgpt, li2025panther, aminian2025fraudtransformer}. Across these systems, entities are still enumerated individually; scalability is addressed at the embedding or loss stage rather than at tokenization.

Existing methods address high-cardinality features through lossy embedding
compression \citep{shi2020compositional, kang2021deep} or scalable training
objectives \citep{yeh2025treasure, babaev2022coles}, and sequential models
\citep{padhi2021tabformer, stein2024step} treat the vocabulary as fixed. None reduces the vocabulary the tokenizer must enumerate. Our work operates directly at the tokenization layer, shrinking the vocabulary of high-cardinality features while preserving lossless reconstruction and entity validity.

\section{Tokenization in Transaction Payment Data}
\label{Data-Problem-Description}

Figure \ref{Fig-Txn-Data-Rep} illustrates how transaction payment data appears when fed into a transformer model. It is multivariate time-series data in which each column is a feature and each row is a single payment, including an account number identifying the owner, date/time fields, and other categorical or numerical columns. To use this data with a transformer, we convert it into sequences of ordered transactions belonging to the same account. In our study, one approach is to flatten features left-to-right within a transaction and order transactions from oldest to newest. Sequencing alone is insufficient; feature values must also be tokenized into numbers. Tokenization scales poorly: while categorical features are easy to handle on small datasets, at hundreds of billions of transactions, fields such as merchant name may contain hundreds of millions of unique values, inflating the vocabulary and causing out-of-memory failures.

\begin{figure}
    \centering
    \includegraphics[width=1\linewidth]{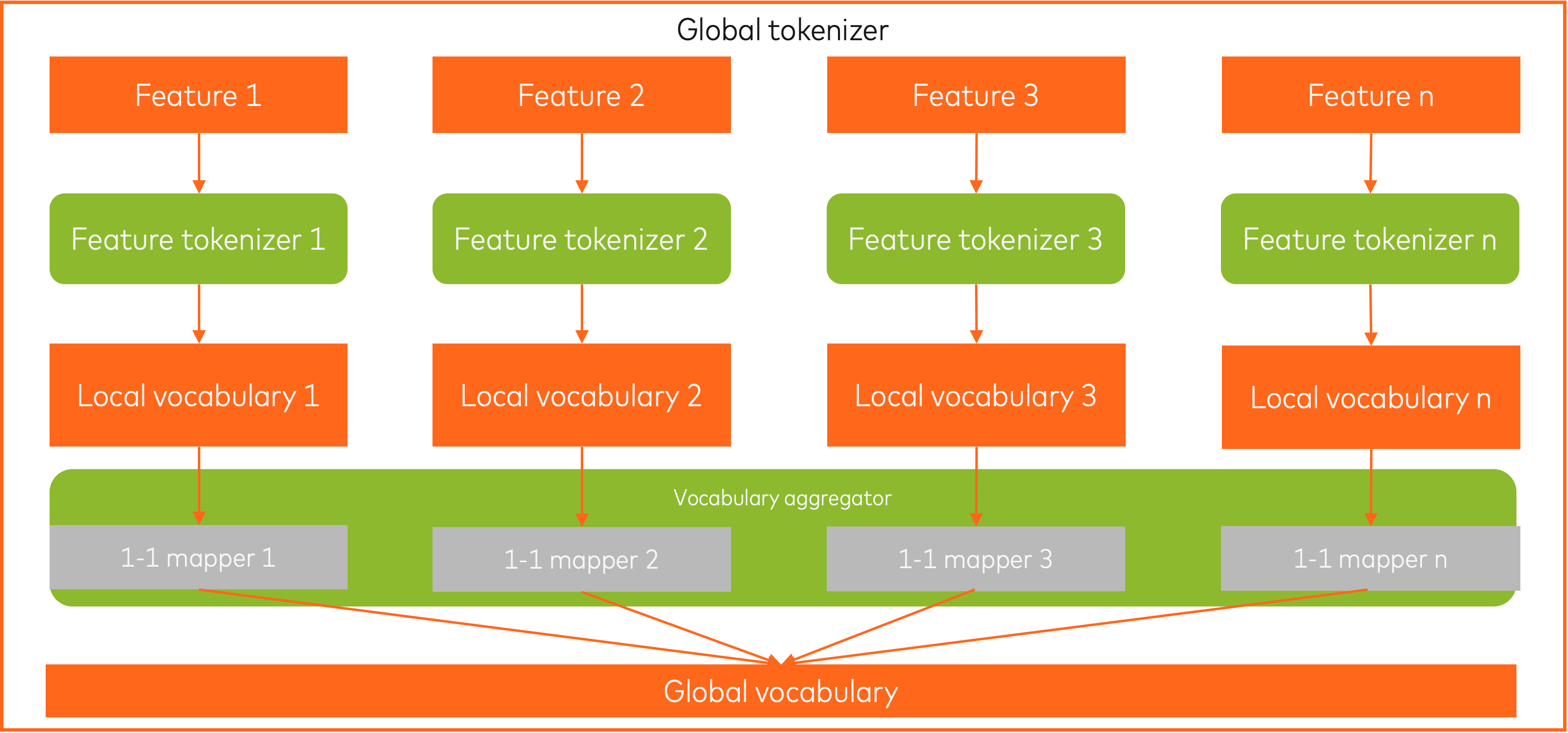}
    \caption{Hierarchical architecture of the global tokenizer.}
    \label{Fig-Hier-Tok}
\end{figure}

\section{Scalable Tokenization}
\label{Scalable-Tokenization}
In this section, we propose a designed solution for building a comprehensive, scalable, and efficient tokenizer on transaction payment data. The tokenizer must support both numerical and categorical features. Furthermore, it must produce a vocabulary with small size but enough to cover high cardinality categorical features, which potentially can reach hundreds of millions of unique values.

\subsection{Hierarchical Architecture}
In Figure \ref{Fig-Hier-Tok} we propose the hierarchical architecture of a global tokenizer that includes a set of n feature tokenizers and a vocabulary aggregator. Each feature tokenizer is responsible for tokenizing one feature and creates a local vocabulary. Then, all local vocabularies are aggregated by the aggregator to form the final global vocabulary during the training process. Our work includes four types of feature tokenizers, to support directly or indirectly categorical or numerical features.

\subsection{Direct Numerical Feature Tokenizer}
\label{dir-num-tok}
This feature tokenizer is applied to a numerical feature. The numeric value of the feature is used directly for embedding computation by conducting a linear layer of shape $(1, embedding\_size)$ to convert this value to an embedding vector. Hence, the local vocabulary size of this tokenizer type is $0$.

\begin{algorithm}
    \caption{Algorithms designed for an indirect categorical feature tokenizer: A. Training algorithm to build its local vocabulary, B. Encode algorithm and C. Decode algorithm.}
    \textbf{A. Training algorithm}
    \begin{algorithmic}
        \State Input: S is a fixed number of tokens to tokenize a value.
        \State Step A1: Assign X as the number of unique values of the feature.
        \State Step A2: Create L as a list of X continuous integers 0, ..., X-1 with equal lengths, e.g. X = 13420:
            \begin{itemize}
                \item L = [00000, 00001, 00002, ..., 10012, ..., 13419].
            \end{itemize}
        \State Step A3: Create M as a 1-1 mapping function to map every unique value of the feature to L.
        \State Step A4: For every value in L, break the value into S equal parts and group them into S lists L1, …, LS. For example with S = 3 and X = 13420: 
            \begin{itemize}
                \item L1 = unique([00, 00, 00, ..., 10, ..., 13]) = [00, 01, ..., 13].
                \item L2 = unique([00, 00, 00, ..., 01, ..., 41]) = [00, 01, ..., 99].
                \item L3 = unique([0, 1, 2, ..., 2, ..., 9]) = [0, 1, ..., 9].
            \end{itemize}
        \State The local vocabulary is Vf = [1, 2, …, (|L1| + |L2| + … + |LS|)], where |Li| denotes the size of Li.
    \end{algorithmic}
    \textbf{B. Encode algorithm}
    \begin{algorithmic}
        \State Step B1: For a value of the feature, map the value into L-value using the map M.
        \State Step B2: Break L-value to S intermediate values which are mapped to S tokens with sub-maps Mi.
        \end{algorithmic}
    \textbf{C. Decode algorithm}
    \begin{algorithmic}
        \State Step C1: To predict a value for the feature, predict S tokens and map them back to intermediate values using the sub-map Mi.
        \State Step C2: Combine the S intermediate values to form L-value which is mapped to a final predicted value using the map M.
        \end{algorithmic}    
\label{alg1}
\end{algorithm}

\subsection{Direct Categorical Feature Tokenizer}
\label{dir-cat-tok}
This feature tokenizer is applied to a categorical feature with low cardinality (a few hundreds unique values). Each unique value is considered and mapped directly to a distinct token. Therefore, the size of the corresponding local vocabulary is equal to the number of unique values of the feature.

\subsection{Indirect Numerical Feature Tokenizer}
Instead of being tokenized directly as in Section \ref{dir-num-tok}, a numerical feature can also be tokenized indirectly by binning it into multiple bins and then tokenizing it as in Section \ref{dir-cat-tok}. Therefore, the size of the local vocabulary of this tokenizer type is equal to the number of bins used to bin the feature.

\begin{figure}
    \centering
    \includegraphics[width=0.9\linewidth, height=4.05cm]{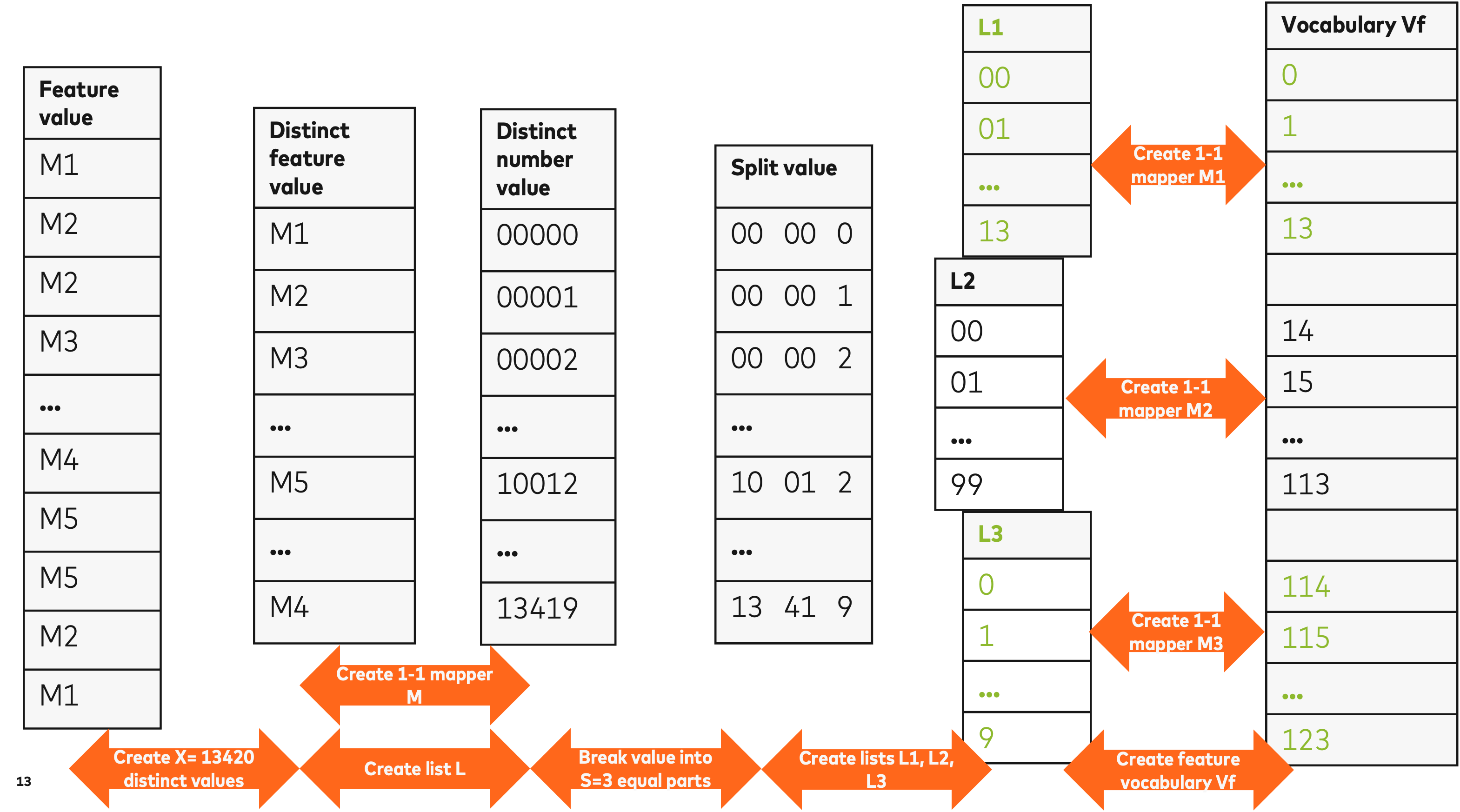}
    \caption{Illustration of how the training algorithm of an indirect categorical feature tokenizer works.}
    \label{mer-fea-tok}
\end{figure}

\subsection{Indirect Categorical Feature Tokenizer}
\label{indirect-cat-tokenizer}
When a categorical feature has high cardinality, tokenizing it with the feature tokenizer in Section \ref{dir-cat-tok} risks an out-of-memory error during training because it will return a very large vocabulary. Alternatively, we can use available subword tokenizers such as byte-pair encoding \citep{sennrich2016neural}, word-piece \citep{wu2016googlesneuralmachinetranslation} or sentence-piece \citep{kudo2018sentencepiecesimplelanguageindependent} to limit the vocabulary size by encoding each value of the feature into multiple tokens. However, in the decoding phase, we also need multiple tokens to decode back to a value for the feature. When being applied to tokenizing a feature of transaction payment data, the drawback of these tokenizers is that we cannot control how many tokens are needed for decoding. This number of needed tokens is dynamic and depends on the runtime of a prediction model. This causes troubles on generating a valid transaction, e.g., when a prediction model cannot generate a valid merchant number. Unlike text, categorical feature values in transaction payment data always refer to meaningful entities and cannot be generated arbitrarily. Therefore, we propose a novel approach described in Algorithm \ref{alg1} to tackle this issue. This algorithm also represents each value of the feature with multiple tokens to limit the vocabulary size, but generates meaningful feature values during the decoding phase.

We provide a visual explanation for Algorithm \ref{alg1} in Figure \ref{mer-fea-tok} to show actionable steps of the algorithm. As we can see in the example in Figure \ref{mer-fea-tok}, we are able to represent an indirect categorical feature of 13420 unique values with only 124 distinct tokens. With this approach, we can easily use a few thousands distinct tokens to represent a feature with hundreds millions of unique values. It should be noted that there is a minor issue with this approach when a trained model can accidentally generate a value outside the range. For example, in Figure \ref{mer-fea-tok}, the model can generate values in $[13420, 13999]$. However, in our experiments, we only catch this rare case one every tens of millions test sequences, and we simply consider it as a failed prediction if it occurs.

\subsection{Global Tokenizer}
The training, encoding, and decoding approaches of the global tokenizer are described in Algorithm \ref{alg2}. As we can see in step A2, the global vocabulary size is equal to sum of all local vocabularies' sizes. As all types of local tokenizer have a small local vocabulary, the global vocabulary size is trivial.

\begin{algorithm}
    \caption{Algorithms designed for the global tokenizer: A. Training algorithm to build the global vocabulary, B. Encode algorithm and C. Decode algorithm.}
    \textbf{A. Training algorithm}
    \begin{algorithmic}
        \State Input: Tokenizer type of each feature in the training data must be pre-configured.
        \State Step A1: Train each feature i to obtain its local vocabulary denoted as Vi.
        \State Step A2: The vocabulary aggregator will simply aggregate all the local vocabularies to form a global vocabulary for the global tokenizer as V = [1, 2, …, $\sum|Vi|$]:
            \begin{itemize}
                \item Global token set of feature 1 is 1, 2, …, |V1|.
                \item Global token set of feature 2 is |V1|+1, |V1|+2, …, |V1|+|V2| and so on.
            \end{itemize}
        \State Step A3: For each feature, we will also create a corresponding 1-1 feature map between the vocabulary Vi and the global token set of the feature.
    \end{algorithmic}
    \textbf{B. Encode algorithm}
    \begin{algorithmic}
        \State Step B1: Encode the value to one or more local tokens in the local vocabulary of the feature.
        \State Step B2: Map the local tokens to global tokens using feature map of the feature.
        \end{algorithmic}
    \textbf{C. Decode algorithm}
    \begin{algorithmic}
        \State Step C1: Map the global tokens to local tokens using feature map of the feature.
        \State Step C2: Decode local tokens to feature value.
        \end{algorithmic}
\label{alg2}
\end{algorithm}

\begin{table}
  \begin{center}
    \begin{tabular}{| c | c | c | c |} 
      \hline
      Dataset & Transactions & Cardholders & System \\
      \hline
      Small & 8559105 & 99992 & 1 x 16GB T4 GPU \\ 
      Medium & 56750680 & 999995 & 4 x 16GB T4 GPU \\
      Large & 865238012 & 9966260 & 8 x 24GB L4 GPU \\
      \hline
    \end{tabular}
  \end{center}
  \caption{Dataset statistics and system configuration.}
  \label{Dataset-Stats}
\end{table}

\section{Experimental Results}
\label{exp-result}
In this section, we present our experiments on the decoder and encoder models as well as their modeling performance.

\subsection{Decoder Model Results}
Table \ref{Dataset-Stats} describes the datasets and configurations. We ran three experiments (small, medium, large) comparing the scalable tokenizer against a base tokenizer that assigns one token per unique value. Since categorical payment values map to meaningful entities, per-value encoding guarantees valid decoded transactions. 

The decoder is a transformer that predicts a cardholder's next transaction from their past transactions. We train two decoders—one per tokenizer—and compare them in Table \ref{Performance-Accuracy}. Surprisingly, the scaled-tokenizer model matches or slightly outperforms the base at larger scales. We attribute this to the added flexibility of representing the column with multiple tokens, aided by positional encodings that help the model identify each column's small token set.

\begin{table}
\begin{center}
  \begin{tabular}{| c | c | c | c | c | c | c |}
    \hline
    \multirow{2}{*}{Feature} &
      \multicolumn{2}{| c |}{Small} &
      \multicolumn{2}{| c |}{Medium} &
      \multicolumn{2}{| c |}{Large} \\
    & Base & Scaled & Base & Scaled & Base & Scaled \\
    \hline
    ami & 0.2391 & \bf{0.2654} & \bf{0.2941} & 0.2927 & 0.3127 & \bf{0.3155} \\
    aid & 0.3052 & \bf{0.3087} & \bf{0.3362} & 0.3320 & 0.3571 & \bf{0.3585} \\
    mcc & \bf{0.3528} & 0.3487 & \bf{0.3679} & 0.3662 & 0.3843 & \bf{0.3846} \\
    inp & 0.5538 & \bf{0.5581} & \bf{0.5653} & 0.5608 & 0.5709 & \bf{0.5719} \\
    amt & 0.7712 & \bf{0.7854} & \bf{0.7795} & 0.7692 & 0.7891 & \bf{0.7899} \\
    \hline
  \end{tabular}
\end{center}
\caption{Prediction accuracy of the decoders; ami, aid, mcc, inp and amt refer to features agg\_mer\_id, acq\_id, mcc\_code, input\_mode and txn\_amt, respectively.}
\label{Performance-Accuracy}
\end{table}

Beyond the modest accuracy gains, the scaled tokenizer's main benefit is scalability. Table \ref{Performance-Training} shows its vocabulary grows slowly with data size and stays roughly half that of the base tokenizer. Since large vocabularies inflate the softmax and logit layers and strain GPU memory, the smaller vocabulary lets us increase batch size, cutting per-epoch training time.

\begin{table}
\begin{center}
  \begin{tabular}{| c | c | c | c | c | c | c |}
    \hline
    \multirow{2}{*}{Metric} &
      \multicolumn{2}{| c |}{Small} &
      \multicolumn{2}{| c |}{Medium} &
      \multicolumn{2}{| c |}{Large} \\
    & Base & Scaled & Base & Scaled & Base & Scaled \\
    \hline
    Train time & 1005 & \bf{980} & 2121 & \bf{1939} & 26645 & \bf{25809} \\
    Batch size & 200 & \bf{240} & 170 & \bf{215} & 130 & \bf{155} \\
    Vocab size & 13919 & \bf{8413} & 17362 & \bf{9256} & 22758 & \bf{10091} \\
    Reduction & -- & \textbf{39.6}\% & -- & \textbf{46.7}\% & -- & \textbf{55.65}\% \\
    \hline
  \end{tabular}
\end{center}
\caption{Training performance of the tokenizers. Batch size is tuned to fully leverage GPU memory. Train time (seconds) is per epoch and reduction is on vocabulary size.}
\label{Performance-Training}
\end{table}

\subsection{Encoder Model Results}
\label{Encoder-Results}
We train two identical transformer-based masked language encoder models (128-dim, 2 layers, 4 heads; one epoch on 8 $\times$ H100 GPUs) on card transaction sequences, differing only in tokenization: the base tokenizer versus the scaled tokenizer on two datasets with 100K and 2M cardholders.

\subsubsection{Training Efficiency}
Table~\ref{Encoder-Training} reports training cost. The scaled tokenizer is
$4.68\times$ faster at 100k and $21.1\times$ faster at 2M cards, cutting the 2M run
from $11.1$ hours to $31$ minutes. The advantage \emph{grows} with scale because the
two tokenizers behave differently as data volume increases. Under direct
tokenization, every newly observed entity adds tokens, so the vocabulary explodes from
$1.13$M to $6.98$M and the embedding and output matrices inflate the model from
$145$M to $894$M parameters. The scaled tokenizer factors high-cardinality fields into
bounded sub-token ranges, holding the vocabulary near-constant
($5{,}272 \rightarrow 7{,}798$; $99.9\%$ smaller at 2M) and the model at $\sim\!2$M
parameters ($394\times$ smaller). Since the trainable backbone is identical
($\sim\!1.2$M parameters) for both tokenizers and both scales, the entire gap is
attributable to vocabulary size, not model capacity.

This divergence becomes decisive at production scale. At $10$M cards, direct
tokenization runs out of GPU memory --- its embedding and output tables no longer fit
--- while the scaled tokenizer continues to train efficiently. Moreover, the compact
footprint of the scaled tokenizer leaves substantial memory headroom: whereas both
runs above use a matched effective batch of $16$ for a fair comparison, the scaled
tokenizer admits batches $30$--$50\times$ larger (scale-dependent), further compounding
its throughput advantage; the direct tokenizer cannot, as its vocabulary matrices
dominate memory. Finally, all results are from a \emph{single} epoch, so the accuracy
of the scaled tokenizer is a conservative floor: additional epochs, which its
$21\times$ lower cost makes readily affordable, are expected to improve it further.

\begin{table}[ht]
\begin{center}
  \begin{tabular}{|l|c|c|c|c|}
    \hline
    \multirow{2}{*}{Benchmark} &
      \multicolumn{2}{|c|}{100k} &
      \multicolumn{2}{|c|}{2M} \\
    & Base & Scaled & Base & Scaled \\
    \hline
    Training time (s)        & 267 & \textbf{57}    & 39{,}822 & \textbf{1{,}885} \\
    Training speedup         & --  & \textbf{4.68}$\times$ & -- & \textbf{21.1}$\times$ \\
    Vocabulary size          & 1{,}125{,}458 & \textbf{5{,}272} & 6{,}979{,}975 & \textbf{7{,}798} \\
    Vocabulary reduction     & --  & \textbf{99.5}\% & -- & \textbf{99.9}\% \\
    Total parameters         & 145M & \textbf{1.95M} & 894M & \textbf{2.27M} \\
    Trainable parameters     & 1.19M & 1.27M & 1.19M & 1.27M \\
    Model size reduction     & --  & \textbf{74}$\times$ & -- & \textbf{394}$\times$ \\
    \hline
  \end{tabular}
\end{center}
\caption{Encoder training efficiency and model footprint (single epoch, effective
batch $16$, $8{\times}$H100 GPUs).}
\label{Encoder-Training}
\end{table}

\subsubsection{Masked Language Modeling Accuracy}
Table~\ref{Encoder-MLM} reports field-strict MLM accuracy --- the fraction of masked
tokens recovered exactly --- and the overall importance-weighted accuracy. Field-strict
is a conservative metric for the scaled tokenizer, since factored fields require
\emph{all} sub-tokens to be correct; the corresponding token-level accuracy is higher
(at 2M, \texttt{agg\_mer\_id} reaches $0.5804$ token-level vs.\ $0.7697$ field-strict,
and \texttt{merch\_id} $0.3719$ vs.\ $0.5199$).

At 100k the tokenizers are comparable, with the direct tokenizer marginally ahead
overall ($0.4961$ vs.\ $0.4680$): a $1.13$M vocabulary is still tractable at this
scale. The ordering reverses at 2M. On the shared direct-categorical fields
(\texttt{mcc\_code}, \texttt{input\_mode}, \texttt{acq\_id}), which both methods
tokenize identically, the two stay within noise. The gap is concentrated in the
high-cardinality fields: the scaled tokenizer predicts \texttt{agg\_mer\_id} at
$0.7697$ and \texttt{merch\_id} at $0.5199$, whereas the direct tokenizer must recover
a single entity from a $\sim\!7$M-way softmax and degrades sharply. The scaled
tokenizer hence leads on overall accuracy ($0.7569$ vs.\ $0.68$) while training
$21\times$ faster in a $394\times$ smaller model --- and does so after only one epoch.

\begin{table}[ht]
\begin{center}
  \begin{tabular}{|l|c|c|c|c|}
    \hline
    \multirow{2}{*}{Field} &
      \multicolumn{2}{|c|}{100k} &
      \multicolumn{2}{|c|}{2M} \\
    & Base & Scaled & Base & Scaled \\
    \hline
    \texttt{mcc\_code}    & \textbf{0.6522} & 0.6115 & 0.8331 & \textbf{0.8358} \\
    \texttt{input\_mode}  & \textbf{0.6187} & 0.6116 & 0.8285 & \textbf{0.8302} \\
    \texttt{acq\_id}      & \textbf{0.5103} & 0.4217 & 0.7908 & \textbf{0.7960} \\
    \texttt{agg\_mer\_id} & \textbf{0.4485} & 0.4305 & 0.5804 & \textbf{0.7697} \\
    \texttt{merch\_id}    & 0.1407 & \textbf{0.1718} & 0.3719 & \textbf{0.5199} \\
    \hline
    Overall (field-strict) & \textbf{0.4961} & 0.4680 & 0.6789 & \textbf{0.7569} \\
    \hline
  \end{tabular}
\end{center}
\caption{Field-strict MLM accuracy and overall importance-weighted accuracy (single epoch).}
\label{Encoder-MLM}
\end{table}

\section{Conclusions and Future Work}
This work introduces a scalable tokenization approach for applying transformers to large-scale payment transaction data. Its key contribution is an indirect categorical tokenizer that decomposes high-cardinality features into fixed-length sub-token sequences while preserving semantic validity — a constraint that distinguishes structured financial data from natural language.

The vocabulary compression method enables transformer training on datasets with hundreds of millions of unique categorical values that would otherwise exceed GPU memory, with consistent performance across single- and multi-GPU setups and deterministically guarantees that predictions map to valid entities. Future work will explore more efficient attention mechanisms and other high-cardinality structured data domains.
\bibliographystyle{plainnat}
\bibliography{citations}

@article{huang2020tabtransformer,
  author  = {Huang, Xin and Khetan, Ashish and Cvitkovic, Milan and Karnin, Zohar},
  title   = {{TabTransformer}: Tabular Data Modeling Using Contextual Embeddings},
  journal = {arXiv preprint arXiv:2012.06678},
  year    = {2020}
}

@inproceedings{gorishniy2021revisiting,
  author    = {Gorishniy, Yury and Rubachev, Ivan and Khrulkov, Valentin and Babenko, Artem},
  title     = {Revisiting Deep Learning Models for Tabular Data},
  booktitle = {Advances in Neural Information Processing Systems},
  volume    = {34},
  year      = {2021}
}

@article{somepalli2021saint,
  author  = {Somepalli, Gowthami and Goldblum, Micah and Schwarzschild, Avi and Bruss, C. Bayan and Goldstein, Tom},
  title   = {{SAINT}: Improved Neural Networks for Tabular Data via Row Attention and Contrastive Pre-Training},
  journal = {arXiv preprint arXiv:2106.01342},
  year    = {2021}
}

@inproceedings{wang2022transtab,
  author    = {Wang, Zifeng and Sun, Jimeng},
  title     = {{TransTab}: Learning Transferable Tabular Transformers Across Tables},
  booktitle = {Advances in Neural Information Processing Systems},
  volume    = {35},
  year      = {2022}
}

@article{dou2025transactiongpt,
  author  = {Dou, Yingtong and Jiang, Zhimeng and Zhang, Tianyi and Hu, Mingzhi and Xu, Zhichao and Jain, Shubham and Saini, Uday Singh and Fan, Xiran and Sun, Jiarui and Pan, Menghai and Wang, Junpeng and Dai, Xin and Wang, Liang and Yeh, Chin-Chia Michael and Fan, Yujie and Zheng, Yan and Rakesh, Vineeth and Chen, Huiyuan and Wang, Guanchu and Bendre, Mangesh and Zhuang, Zhongfang and Li, Xiaoting and Aboagye, Prince and Lai, Vivian and Xu, Minghua and Yang, Hao and Cai, Yiwei and Das, Mahashweta and Chen, Yuzhong},
  title   = {{TransactionGPT}},
  journal = {arXiv preprint arXiv:2511.08939},
  year    = {2025}
}

@inproceedings{shi2020compositional,
  author    = {Shi, Hao-Jun Michael and Mudigere, Dheevatsa and Naumov, Maxim and Yang, Jiyan},
  title     = {Compositional Embeddings Using Complementary Partitions for Memory-Efficient Recommendation Systems},
  booktitle = {Proceedings of the 26th ACM SIGKDD International Conference on Knowledge Discovery and Data Mining},
  pages     = {165--175},
  year      = {2020}
}

@inproceedings{kang2021deep,
  author    = {Kang, Wang-Cheng and Cheng, Derek Zhiyuan and Yao, Tiansheng and Yi, Xinyang and Chen, Ting and Hong, Lichan and Chi, Ed H.},
  title     = {Learning to Embed Categorical Features Without Embedding Tables for Recommendation},
  booktitle = {Proceedings of the 27th ACM SIGKDD International Conference on Knowledge Discovery and Data Mining},
  year      = {2021}
}

@article{yeh2025treasure,
  author  = {Yeh, Chin-Chia Michael and Saini, Uday Singh and Dai, Xin and Fan, Xiran and Jain, Shubham and Fan, Yujie and Sun, Jiarui and Wang, Junpeng and Pan, Menghai and Dou, Yingtong and Chen, Yuzhong and Rakesh, Vineeth and Wang, Liang and Zheng, Yan and Das, Mahashweta},
  title   = {{TREASURE}: The {Visa} Payment Foundation Model for High-Volume Transaction Understanding},
  journal = {arXiv preprint arXiv:2511.19693},
  year    = {2025}
}

@inproceedings{padhi2021tabformer,
  author    = {Padhi, Inkit and Schiff, Yair and Melnyk, Igor and Rigotti, Mattia and Mroueh, Youssef and Dognin, Pierre and Ross, Jerret and Nair, Ravi and Altman, Erik},
  title     = {Tabular Transformers for Modeling Multivariate Time Series},
  booktitle = {ICASSP 2021 --- IEEE International Conference on Acoustics, Speech and Signal Processing},
  pages     = {3565--3569},
  year      = {2021}
}

@article{stein2024step,
  author  = {Stein, Alex and Sharpe, Samuel and Bergman, Doron and Kumar, Senthil and Bruss, C. Bayan and Dickerson, John and Goldstein, Tom and Goldblum, Micah},
  title   = {A Simple Baseline for Predicting Events with Auto-Regressive Tabular Transformers},
  journal = {arXiv preprint arXiv:2410.10648},
  year    = {2024}
}

@inproceedings{gorishniy2022embeddings,
  author    = {Gorishniy, Yury and Rubachev, Ivan and Babenko, Artem},
  title     = {On Embeddings for Numerical Features in Tabular Deep Learning},
  booktitle = {Advances in Neural Information Processing Systems},
  volume    = {35},
  year      = {2022}
}

@inproceedings{zhang2023fatatrans,
  author    = {Zhang, Dongyu and Wang, Liang and Dai, Xin and Jain, Shubham and Wang, Junpeng and Fan, Yujie and Yeh, Chin-Chia Michael and Zheng, Yan and Zhuang, Zhongfang and Zhang, Wei},
  title     = {{FATA-Trans}: Field and Time-Aware Transformer for Sequential Tabular Data},
  booktitle = {Proceedings of the 32nd ACM International Conference on Information and Knowledge Management (CIKM)},
  pages     = {3247--3256},
  year      = {2023}
}

@article{luetto2025unittab,
  author  = {Luetto, Simone and Garuti, Fabrizio and Sangineto, Enver and Forni, Lorenzo and Cucchiara, Rita},
  title   = {One Transformer for All Time Series: Representing and Training with Time-Dependent Heterogeneous Tabular Data},
  journal = {Machine Learning},
  volume  = {114},
  year    = {2025}
}

@inproceedings{babaev2019etrnn,
  author    = {Babaev, Dmitrii and Savchenko, Maxim and Tuzhilin, Alexander and Umerenkov, Dmitrii},
  title     = {{ET-RNN}: Applying Deep Learning to Credit Loan Applications},
  booktitle = {Proceedings of the 25th ACM SIGKDD International Conference on Knowledge Discovery and Data Mining},
  pages     = {2183--2190},
  year      = {2019}
}

@inproceedings{khazane2019deeptrax,
  author    = {Bruss, C. Bayan and Khazane, Anish and Rider, Jonathan and Serpe, Richard and Gogoglou, Antonia and Hines, Keegan E.},
  title     = {{DeepTrax}: Embedding Graphs of Financial Transactions},
  booktitle = {IEEE International Conference on Machine Learning and Applications},
  year      = {2019}
}

@inproceedings{babaev2022coles,
  author    = {Babaev, Dmitrii and Kireev, Ivan and Ovsov, Nikita and Ivanova, Mariya and Gusev, Gleb and Nazarov, Ivan and Tuzhilin, Alexander},
  title     = {{CoLES}: Contrastive Learning for Event Sequences with Self-Supervision},
  booktitle = {Proceedings of the 2022 International Conference on Management of Data (SIGMOD)},
  year      = {2022}
}

@article{bazarova2024universal,
  author  = {Bazarova, Alexandra and Kovaleva, Maria and Kuleshov, Ilya and Romanenkova, Evgenia and Stepikin, Alexander and Yugay, Alexandr and Mollaev, Dzhambulat and Kireev, Ivan and Savchenko, Andrey and Zaytsev, Alexey},
  title   = {Learning Transactions Representations for Information Management in Banks: Mastering Local, Global, and External Knowledge},
  journal = {arXiv preprint arXiv:2404.02047},
  year    = {2024}
}

@inproceedings{skalski2023foundation,
  author    = {Skalski, Piotr and Sutton, David and Burrell, Stuart and Perez, Iker and Wong, Jason},
  title     = {Towards a Foundation Purchasing Model: Pretrained Generative Autoregression on Transaction Sequences},
  booktitle = {Proceedings of the Fourth ACM International Conference on AI in Finance (ICAIF)},
  pages     = {141--149},
  year      = {2023}
}

@article{aminian2025fraudtransformer,
  author  = {Aminian, Gholamali and Elliott, Andrew and Li, Tiger and Wong, Timothy Cheuk Hin and Dehon, Victor Claude and Szpruch, Lukasz and Maple, Carsten and Read, Christopher and Brown, Martin and Reinert, Gesine and Mamouei, Mohammad},
  title   = {{FraudTransformer}: Time-Aware {GPT} for Transaction Fraud Detection},
  journal = {arXiv preprint arXiv:2509.23712},
  year    = {2025}
}

@article{li2025panther,
  author  = {Li, Guilin and Zhang, Yun and Chen, Xiuyuan and Li, Chengqi and Wang, Bo and Kong, Linghe and Wang, Wenjia and Huang, Weiran and Tan, Matthias Hwai Yong},
  title   = {{PANTHER}: Generative Pretraining Beyond Language for Sequential User Behavior Modeling},
  journal = {arXiv preprint arXiv:2510.10102},
  year    = {2025}
}

@misc{bruelgabrielsson2025behaviorgpt,
  author       = {Br{\"{u}}el-Gabrielsson, Rickard and others},
  title        = {A Foundation Model for Consumption, Transactions, and Actions: The Inception of {BehaviorGPT}},
  howpublished = {Unbox AI Research Blog},
  year         = {2025}
}

@article{borisov2022deep,
  author  = {Borisov, Vadim and Leemann, Tobias and Se{\ss}ler, Kathrin and Haug, Johannes and Pawelczyk, Martin and Kasneci, Gjergji},
  title   = {Deep Neural Networks and Tabular Data: A Survey},
  journal = {IEEE Transactions on Neural Networks and Learning Systems},
  volume  = {33},
  number  = {11},
  pages   = {5129--5149},
  year    = {2022}
}

@article{jiang2025representation,
  author  = {Jiang, Jun-Peng and Liu, Si-Yang and Cai, Hao-Run and Zhou, Qile and Ye, Han-Jia},
  title   = {Representation Learning for Tabular Data: A Comprehensive Survey},
  journal = {arXiv preprint arXiv:2504.16109},
  year    = {2025}
}

@article{somvanshi2024survey,
  author  = {Somvanshi, Shriyank and Das, Subasish and Javed, Syed Aaqib and Antariksa, Gian and Hossain, Ahmed},
  title   = {A Survey on Deep Tabular Learning},
  journal = {arXiv preprint arXiv:2410.12034},
  year    = {2024}
}

@inproceedings{sennrich2016neural,
  author    = {Sennrich, Rico and Haddow, Barry and Birch, Alexandra},
  title     = {Neural Machine Translation of Rare Words with Subword Units},
  booktitle = {Proceedings of the 54th Annual Meeting of the Association for Computational Linguistics (Volume 1: Long Papers)},
  pages     = {1715--1725},
  year      = {2016},
  publisher = {Association for Computational Linguistics},
  address   = {Berlin, Germany}
}

@inproceedings{vaswani2017attention,
  author    = {Vaswani, Ashish and Shazeer, Noam and Parmar, Niki and Uszkoreit, Jakob and Jones, Llion and Gomez, Aidan N. and Kaiser, {\L}ukasz and Polosukhin, Illia},
  title     = {Attention Is All You Need},
  booktitle = {Advances in Neural Information Processing Systems},
  volume    = {30},
  year      = {2017},
  publisher = {Curran Associates, Inc.}
}

@article{wu2016googlesneuralmachinetranslation,
  author  = {Wu, Yonghui and Schuster, Mike and Chen, Zhifeng and Le, Quoc V. and Norouzi, Mohammad and Macherey, Wolfgang and Krikun, Maxim and Cao, Yuan and Gao, Qin and Macherey, Klaus and Klingner, Jeff and Shah, Apurva and Johnson, Melvin and Liu, Xiaobing and Kaiser, {\L}ukasz and Gouws, Stephan and Kato, Yoshikiyo and Kudo, Taku and Kazawa, Hideto and Stevens, Keith and Kurian, George and Patil, Nishant and Wang, Wei and Young, Cliff and Smith, Jason and Riesa, Jason and Rudnick, Alex and Vinyals, Oriol and Corrado, Greg and Hughes, Macduff and Dean, Jeffrey},
  title   = {Google's Neural Machine Translation System: Bridging the Gap between Human and Machine Translation},
  journal = {arXiv preprint arXiv:1609.08144},
  year    = {2016}
}

@article{kudo2018sentencepiecesimplelanguageindependent,
  author  = {Kudo, Taku and Richardson, John},
  title   = {{SentencePiece}: A Simple and Language Independent Subword Tokenizer and Detokenizer for Neural Text Processing},
  journal = {arXiv preprint arXiv:1808.06226},
  year    = {2018}
}

@article{ostroukhov2026pragma,
  author  = {Ostroukhov, Maxim and Mikhailov, Ruslan and Iashin, Vladimir and Sokolov, Artem and Akshonov, Andrei and Protasov, Vitaly and Goncharov, Andrey and Beloborodov, Dmitrii and Mullin, Vince and Enzmann, Roman Yokunda and Kolovos, Georgios and Renders, Jason and Nesterov, Pavel and Repushko, Anton},
  title   = {{PRAGMA}: {Revolut} Foundation Model},
  journal = {arXiv preprint arXiv:2604.08649},
  year    = {2026}
}

@inproceedings{borisov2023great,
  author    = {Borisov, Vadim and Se{\ss}ler, Kathrin and Leemann, Tobias and Pawelczyk, Martin and Kasneci, Gjergji},
  title     = {Language Models are Realistic Tabular Data Generators},
  booktitle = {International Conference on Learning Representations (ICLR)},
  year      = {2023}
}

@inproceedings{zhu2023xtab,
  author    = {Zhu, Bingzhao and Shi, Xingjian and Erickson, Nick and Li, Mu and Karypis, George and Shoaran, Mahsa},
  title     = {{XTab}: Cross-Table Pretraining for Tabular Transformers},
  booktitle = {Proceedings of the 40th International Conference on Machine Learning (ICML)},
  year      = {2023}
}

\end{document}